\documentclass[11pt]{article}

\usepackage[preprint]{acl}

\usepackage{times}
\usepackage{latexsym}
\usepackage{booktabs}

\usepackage[T1]{fontenc}
\usepackage[utf8]{inputenc}

\usepackage{microtype}

\usepackage{inconsolata}

\usepackage{graphicx}

\title{GLaD: Global Latent Diffusion for Flexible Reasoning\\[0.4em]
}
\author{Anika Misra\thanks{Work done as part of ongoing Master's Thesis at the University of Michigan.} \\
  University of Michigan \\
  \texttt{anmisra@umich.edu} \\\And
  David Jurgens \\
  University of Michigan \\
  \texttt{jurgens@umich.edu} \\}

\begin{document}
\maketitle
\begin{abstract}

Long chain-of-thought reasoning improves LLM performance but requires slow, expensive inference, since tokens are generated one-by-one. Furthermore, autoregressive methods impose sequential generation on reasoning tasks that need not follow a linear order. Recent latent diffusion methods explore reasoning in a continuous space, but reasoning steps are still generated sequentially. We propose GLaD (\textbf{G}lobal \textbf{La}tent \textbf{D}iffusion), which learns to compress entire reasoning chains of up to 5,000 tokens into a small number of latent blocks (2 to 14), and then generate these latent representations in parallel with a diffusion model. GLaD also incorporates hierarchical configurations, inspired by top-down, coarse-to-fine reasoning. On Llama-3.1-8B, GLaD demonstrates not only estimated inference speedups of up to 165×, but also improved reasoning performance on most configurations compared to an autoregressive chain-of-thought baseline. These results demonstrate the potential of global latent diffusion to improve both reasoning accuracy and efficiency.
\end{abstract}

\section{Introduction}

Over the years, Large Language Model (LLM) reasoning performance has greatly benefited from the practice of generating natural language explanations before a final answer. These intermediate explanations, known as reasoning chains, generally tend to improve performance as they increase in length \cite{cot_original, when_more_is_less_wu2025lessunderstandingchainofthoughtlength}. The process of generating long reasoning chains has enabled remarkable LLM breakthroughs in math, science, and coding reasoning tasks \cite{yeo2025demystifyinglongchainofthoughtreasoning, Guo_2025}.

\begin{figure}[t]
    \centering
    \includegraphics[width=\linewidth]{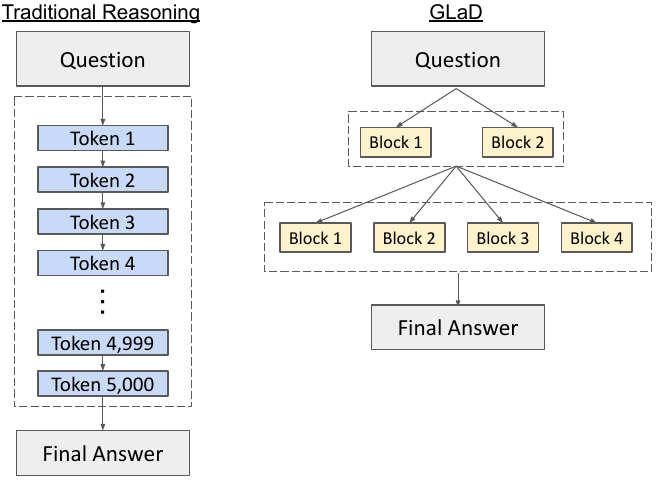}
    \caption{Traditional autoregressive methods (left) generate long reasoning chains sequentially, one token at a time. GLaD (right) compresses long reasoning chains into a few compact latent representations, then uses a diffusion model to flexibly generate them in parallel, inspired by top-down, coarse-to-fine reasoning.}
    \label{fig:ladder_comparison}
\end{figure}

%Multi-agent systems also output reasoning chains when planning, executing, and collaborating with other agents to perform specialized tasks \cite{wu2023autogenenablingnextgenllm, huang2024understandingplanningllmagents}. 

% For example, Long Chain-of-Thought (CoT) reasoning, which incorporates reflection and backtracking behaviors, has led to breakthroughs in complex math and science reasoning tasks \cite{yeo2025demystifyinglongchainofthoughtreasoning}.

% Reasoning chains are also outputted in multi-agent systems to plan, execute specialized tasks, and cooprate with other agents, leading to further reasoning improvements over single LLM systems. 

However, longer reasoning chains also amplify the pre-existing computational bottlenecks of autoregressive LLMs. Cumulative attention costs scale quadratically with sequence length \cite{3524938.3525416}, and each individual token must be generated prior to the next, creating higher inference speed bottlenecks in longer sequences \cite{li2026surveydiffusionlanguagemodels}.

%These issues are even further exacerbated in multi-agent settings, where multiple reasoning chains are required, and an agent must finish its entire response before the next agent can begin its task \cite{yang-etal-2026-streaming}. 

\textbf{Diffusion models} may mitigate some of these bottlenecks. Diffusion models iteratively denoise noisy inputs in parallel, enabling faster inference \cite{li2026surveydiffusionlanguagemodels}. Furthermore, their traditional success in continuous domains \cite{NEURIPS2020_4c5bcfec} makes them naturally suited to reasoning in a continuous \textit{latent} space as opposed to through natural language tokens \cite{lovelace2023latent}. Prior works have demonstrated the benefits of reasoning in a continuous latent space over natural language  \cite{cheng2024compressed, hao2026traininglargelanguagemodels}. LaDiR \cite{ladir} combines these techniques into a \textit{continuous diffusion} framework for intermediate reasoning, outperforming several autoregressive and natural language methods. 

However, the structure of reasoning itself provides another opportunity for diffusion models. Complex reasoning tasks often require a model to \textit{plan}, which involves generating a series of steps to achieve a final goal \cite{motwani2026longcotbenchmarkinglonghorizonchainofthought, wei-etal-2025-plangenllms}. These intermediate steps may have dependencies that do not strictly follow or require a sequential order. Still, autoregressive LLMs reason in a left-to-right order \cite{nie2025largelanguagediffusionmodels}, and while LaDiR enables diffusion-based reasoning within individual steps, dependencies between steps remain sequential \cite{ladir}. This leaves open the question: \textit{How can we use continuous latent diffusion to capture a more abstract reasoning structure?}

%Though autoregressive LLMs reason in a left-to-right order \cite{nie2025largelanguagediffusionmodels} , diffusion models' parallel generation enables bidirectional context and holds great promise for capturing \textit{more flexible reasoning processes}. 

We propose GLaD: \textbf{G}lobal \textbf{La}tent \textbf{D}iffusion, a latent diffusion model that learns to represent \textit{entire reasoning chains} ($\leq 5000$ tokens) as a few compact latent blocks, enabling a global and efficient reasoning structure. Following \citet{ladir}'s methodology, we first train a variational autoencoder (VAE) to compress reasoning chains into latent blocks before training a diffusion reasoner to generate these representations. To further explore reasoning at a global level, GLaD encodes \textit{entire reasoning chains} as latent blocks refined in parallel, independent of individual reasoning steps. GLaD additionally introduces hierarchical configurations with progressively more latent blocks at each successive level, inspired by top-down reasoning.

Across science and coding reasoning tasks, GLaD outperforms the autoregressive baseline in most configurations. Notably, it does so by diffusing as few as \textit{four} latent blocks before generating a final answer, learned from natural language chains originally spanning up to 5,000 tokens. Furthermore, GLaD achieves substantial estimated inference speedups, saving an estimated average of 58.1 seconds \textit{per question} on code reasoning. Our results demonstrate potential for flexible, global, latent diffusion models as an alternative or assistant to natural language reasoning.

%urthermore, diffusion models, traditionally applied to continuous domains \cite{NEURIPS2020_4c5bcfec}, are naturally suited to reasoning in a continuous space.

%Furthermore, reasoning in natural language itself may introduce constraints in the thinking process; recent work has found that reasoning in a continuous \textit{latent} space can surpass traditional Chain-of-Thought \cite{hao2026traininglargelanguagemodels}.

\section{Background}
\begin{figure*}[t]
    \centering
    \includegraphics[width=\textwidth]{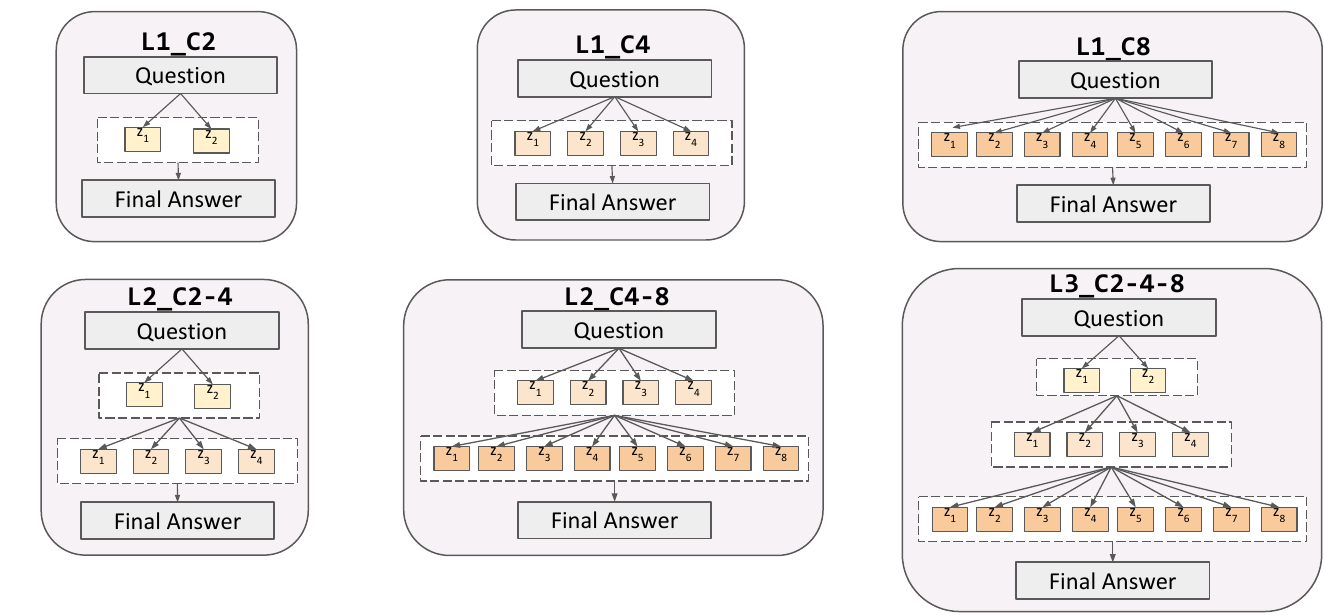}
    \caption{Our six GLaD configurations. The model takes a question in natural language, performs diffusion reasoning in the latent space, and generates the final answer in natural language once again. We deploy a global, top-down reasoning process inspired by coarse-to-fine reasoning.}
    \label{fig:six_configs}
\end{figure*}

\textbf{Diffusion Models: }Diffusion models generate information by reversing a corruption process where small amounts of noise are progressively added to data samples \cite{NEURIPS2020_4c5bcfec}. Unlike autoregressive generation, which generates tokens one-by-one, diffusion allows multiple elements to be generated in parallel and jointly refined at each timestep \cite{li2026surveydiffusionlanguagemodels}. Latent language diffusion models perform diffusion in a continuous latent space \cite{lovelace2023latent}. Additionally, the parallel refinement process of diffusion enables bidirectional context in language generation \cite{li2026surveydiffusionlanguagemodels}. 

\textbf{Reasoning Chains in LLMs: }Chain-of-Thought prompting has been shown to improve reasoning capabilities in LLMs by having models articulate reasoning traces explaining their reasoning steps \cite{wei2022chain, kojima2022large}. Finetuning language models on these verbalized reasoning chains also results in reasoning performance gains  \cite{ho2023large}. Long Chain-of-Thought builds on this and displays deeper reasoning traces with backtracking, reflection, and exploration \cite{chen2026towards}. 

\textbf{Reasoning in a Latent Space: }Latent Chain-of-Thought Reasoning involves reasoning in a continuous latent space rather than explicit language tokens. This can serve as a more natural space for computational reasoning while accelerating inference \cite{chen2026reasoning}. Several approaches have explored latent space reasoning; \citet{hao2026traininglargelanguagemodels} skip the final decoding step and instead directly utilize the last hidden state for reasoning in language models;  \citet{tan2026think} compress groups of reasoning tokens into continuous embeddings before autoregressively predicting them; \citet{shan2025r} compress high-level reasoning plans into latent representations supervised through a plan reconstruction objective. 

\textbf{LaDiR: }\citet{ladir} introduce LaDiR, a method that combines the benefits of flexible diffusion with continuous latent space reasoning. They first train a VAE to compactly learn reasoning blocks (individual sentences, or reasoning steps). After learning how to represent reasoning steps as compact latent representations, a diffusion model is trained in a two-stage process---teacher-forcing and rollout training---with a flow-matching objective. On the same transformer backbone, an autoregressive head is trained to predict the final answer in natural language, and a classifier is trained to predict whether the model should continue reasoning in the diffusion space to execute the next step, or begin generating a final answer. 

\section{Methods}
\subsection{Configurations}
We deploy six GLaD configurations, varying both the number of levels and number of blocks per level. \texttt{L1\_C2}, \texttt{L1\_C4}, and \texttt{L1\_C8} are our single-level configurations, and \texttt{L2\_C2-4}, \texttt{L2\_C4-8}, and \texttt{L3\_C2-4-8} are our multi-level configurations. Each GLaD configuration ranges from two to fourteen 512-dimensional latent blocks, representing a compressed representation of a natural language reasoning chain consisting of up to 5,000 4,096-dimensional tokens. Our six configurations are visualized in Figure \ref{fig:six_configs}. 

Latent blocks are refined in parallel among each level and causally between levels. In multi-level configurations, the number of latent blocks steadily increases across levels, inspired by a coarse-to-fine reasoning process. 

\subsection{Data and Reasoning Chain Construction}
We perform experiments on two datasets, NVIDIA's OpenScienceResasoning dataset \cite{nvidia2025openscience}, which contains multiple-choice questions spanning STEM, law, and economics, and NVIDIA's OpenCodeReasoning dataset \cite{ahmad2025opencodereasoning}, which contains open-ended competitive programming questions in Python. Each question is paired with one or more distilled reasoning traces from DeepSeek-R1, which we use as our natural language reasoning chain to be represented through diffusion. The reasoning trace also contains the model's answer, and we additionally include a \texttt{final\_answer} component that is the correct letter choice in the OpenScience setting, and the correct coding solution in the OpenCode setting. Through this, we obtain our \texttt{question}, \texttt{reasoning\_chain}, and \texttt{final\_answer} format for training. 

\section{Training}
Following LaDiR, we first train a VAE to learn latent representations, then train a diffusion reasoner to predict these representations in the latent space. An autoregressive head is jointly trained to generate the final answer in natural language. GLaD additionally learns entire reasoning chains, rather than individual steps, enabling global reasoning through bidirectional interactions between latent blocks. GLaD further introduces a hierarchical reasoning process, allowing for progressive, coarse-to-fine latent refinement. 

\subsection{VAE}
\textbf{Architecture: }
Following \citet{ladir}, we initialize the encoder and decoder from the pretrained Llama-3.1-8B model \cite{grattafiori2024llama}. $C_{1}$ learnable embeddings are appended to the input reasoning chain and passed through the model. The final $C_{1}$ hidden states are projected through two independent mean and log-variance heads to parametrize a Gaussian distribution, from which we sample $C_{1}$ latent blocks. 

\textbf{Hierarchical extension: }For multi-level configurations, we add on a lightweight two-layer transition network. At each level $l$ beyond the first one, $C_l$ learnable embeddings are passed through the transition network. The $C_{l-1}$ latent blocks from the preceding level are integrated via cross-attention. The resulting hidden states parametrize a Gaussian distribution to sample the $C_l$ latent blocks from. 

\textbf{Training objective:} The VAE is trained by conditioning a frozen decoder to reconstruct the original reasoning chain based on the final encoded latent blocks. Following the $\beta$-VAE framework \cite{higgins2017beta, ladir}, we balance the next-token cross-entropy reconstruction loss, $\mathcal{L}_\mathrm{rec}$, with KL divergence at each level $l$, $\mathcal{L}_\mathrm{KL}^{(l)}$, weighted by $\beta$. We average the KL divergence across all $L$ levels:

\begin{equation}
    \mathcal{L}_{\mathrm{VAE}} =
    \mathcal{L}_{\mathrm{rec}} +
    \frac{\beta}{L}\sum_{l=1}^{L}
    \mathcal{L}_{\mathrm{KL}}^{(l)}.
    \label{eq:vae_loss}
\end{equation}

The learnable embeddings, projection heads, and transition networks are fully fine-tuned while the encoder is finetuned via LoRA \cite{hu2021lora}. Following \citet{ladir}, we also implement robustness augmentations through latent Gaussian noise and input token substitution. Further training details and parameters can be found in Section \ref{sec:training_details} and Appendix \ref{app:additional_training_details}. 
 
\subsection{Latent Reasoner} 

After VAE training, we obtain latent representations of each reasoning chain. Given a question, the latent reasoner is trained to predict these representations through a diffusion head and generate a final answer in natural language through an autoregressive head. These two heads share the same Llama-3.1-8B backbone and are jointly optimized. 

\textbf{Single-level configurations: } Given a specific question, $C$ VAE-encoded latent blocks form a latent representation matrix $Z$. We construct a noisy representation for a randomly sampled timestep $t\sim \mathcal{U}(0,1)$ by linearly interpolating between the ground-truth representation and Gaussian noise:  
\begin{equation}
    Z_t = (1-t)Z + t\epsilon, \epsilon \sim \mathcal{N}(0,1)
    \label{eq:noisy_representation}
\end{equation}

Next, a learnable linear projection maps these noisy latent blocks into the model's embedding space, and passes them through the transformer alongside the question and timestep embeddings. The resulting hidden latent states are projected back into the latent space to predict the velocity along the interpolation path. The target velocity is calculated by simply subtracting the ground-truth latent representation from the sampled Gaussian noise: 

\begin{equation}
    v = \epsilon - Z
    \label{eq:target_velocity}
\end{equation}

The flow-matching loss, $\mathcal{L}_\mathrm{FM}$, is calculated by taking the mean squared error between the predicted velocity and the target velocity. Furthermore, we modify the causal attention of Llama-3.1-8B to allow latent blocks within the same level to attend to each other, enabling bidirectional context.

\textbf{Hierarchical extension: } In the multi-level configurations, both the question and the latent blocks from the earlier levels are inputted into the transformer backbone. Attention remains causal in between levels, and bidirectional in the same level. $\mathcal{L}_\mathrm{FM}$ is averaged across all levels. 

\textbf{Autoregressive head: } To generate the final answer, the question and all preceding latent blocks are passed into the transformer backbone. Following LaDiR, we use a two-stage training process: In the first stage, supplied latent blocks are ground-truth VAE representations, and in the second-stage, supplied latent blocks are directly generated by the diffusion reasoner. The autoregressive head and diffusion head are jointly optimized by combining the diffusion flow-matching loss, $\mathcal{L}_\mathrm{FM}$, and the next-token cross-entropy loss over the answer tokens, $\mathcal{L}_\mathrm{ans}$: 

\begin{equation}
    \mathcal{L}_\mathrm{reasoner} = \lambda_\mathrm{FM}\mathcal{L}_\mathrm{FM} + \lambda_\mathrm{ans}\mathcal{L}_\mathrm{ans}
    \label{eq:diffusion_reasoner_loss}
\end{equation}

The transformer backbone is finetuned via LoRA, the latent projection layers, diffusion heads, and learnable embeddings are fully trained, and the pretrained token embeddings and autoregressive output head remain frozen.

\begin{figure*}[t]
    \centering
    \includegraphics[width=0.7\textwidth]{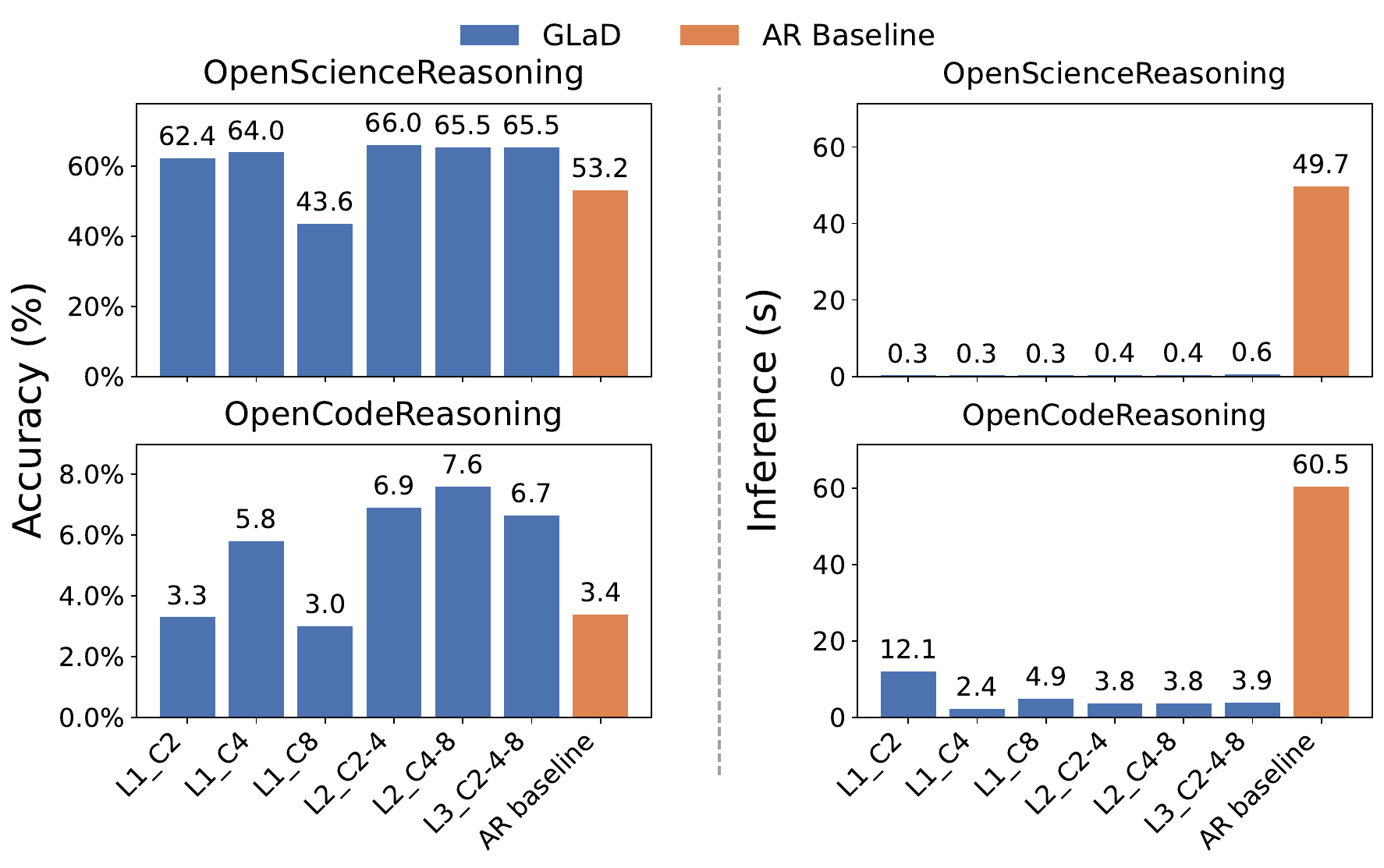}
    \caption{GLaD demonstrates higher test-time accuracies in most configurations (left) and lower estimated inference times per question in all configurations (right) compared to the autoregressive baseline.}
    \label{fig:inference_time_results}
\end{figure*}

\section{Experiments}
\subsection{Training Data}
Training data consists of 100,000 samples for each respective dataset. Since OpenCodeReasoning contains less than 30,000 distinct questions \cite{ahmad2025opencodereasoning}, we permit multiple reasoning traces per question, whereas the OpenScienceReasoning training set consists of only distinct questions. To constrain VAE sequence length, questions with reasoning chains longer than 5,000 tokens are excluded from the training data. Validation and test sets include questions with longer reasoning chains to analyze generalization abilities, and all consist of unique questions only. Further dataset statistics can be found in  Appendix \ref{app:dataset_construction}. 

\subsection{Training Details}
\label{sec:training_details}
For each GLaD configuration, we train the VAE and each of the two reasoner stages for 1 epoch and a 5\% warmup. LoRA uses rank $r=512$ and scaling parameter $\alpha=256$. From Equation \ref{eq:vae_loss}, we set $\beta=10^{-5}$, and from Equation \ref{eq:diffusion_reasoner_loss}, we set $\lambda_\mathrm{FM}=5$ and $\lambda_\mathrm{ans}=1$. Four timesteps are used per hierarchical level. 

\textbf{Autoregressive Baseline: } We separately finetune the Llama-3.1-8B model on each dataset to generate reasoning chains and final answers autoregressively. We use the same training samples, LoRA rank and scaling parameter as the GLaD configurations. Each baseline is trained for 1 epoch with batch size 16, learning rate $2\times10^{-5}$, and a 312-step warmup. Further training hyperparameters for all configurations can be found in Appendix \ref{app:additional_training_details}.  

\subsection{Evaluation}
OpenScienceReasoning compares the regex-extracted predicted multiple-choice answer with the ground-truth letter answer, while OpenCodeReasoning executes generated code solutions against test cases in an isolated execution environment. At inference, the autoregressive baseline is permitted to generate up to 5,000 tokens in thinking and the final answer, while GLaD generates only the final answer in the token-space, with generation limits of 32 tokens for OpenScienceReasoning and 2,500 tokens for OpenCodeReasoning.

\section{Results}

\subsection{Test-time Accuracy}
As shown in the left side of Figure \ref{fig:inference_time_results}, most GLaD configurations outperform the autoregressive baseline, improving test-time accuracy by up to 12.8 percentage points from the autoregressive baseline. Remarkably, in the OpenScienceReasoning task, even diffusing just \textit{two latent blocks} in the \texttt{L1\_C2} configuration outperforms the autoregressive baseline, traditionally consisting of thousand-token-long generations. Of the GLaD configurations, the three multi-level configurations achieve the highest accuracies, while  \texttt{L1\_C8} is the weakest configuration, underperforming the other GLaD configurations as well as the autoregressive baseline.

\subsection{Inference Speedup}
One of the most fundamental advantages of diffusion over autoregressive generation is inference time speedups \cite{li2026surveydiffusionlanguagemodels}. As shown in the right side of Figure \ref{fig:inference_time_results}, GLaD configurations achieve estimated average speedups of up to 165.7$\times$, and save up to an estimated 58.1 seconds \textit{per individual question} on OpenCodeReasoning. The higher inference times in OpenCodeReasoning are due to the autoregressive generation of complete code solutions, rather than the single-letter answer in OpenScienceReasoning. These inference speedup results are estimates rather than full test-set results; further details are in Appendix \ref{app:inference}.

\subsection{Generalization to longer chains}
Though our training data only consisted of questions with reasoning chains $<$5,000 tokens, questions chosen for the test set had no restriction on reasoning chain length. As longer reasoning chains may be associated with more challenging reasoning tasks that require more thinking, we separately analyze performance on questions with associated reasoning chains exceeding 5,000 tokens. Shown in Table \ref{tab:generalization}, GLaD configurations generally achieve higher accuracy on these longer reasoning-associated questions, potentially suggesting a stronger generalization ability to tasks associated with longer reasoning chains than autoregressive methods. 

\begin{table}[t]
    \centering
    \small
    \begin{tabular}{lrr}
        \toprule
        Configuration & OpenScience & OpenCode \\
        \midrule
        L1\_C2     & 36.54 & 1.23 \\
        L1\_C4     & 37.25 & 2.21 \\
        L1\_C8     & 29.41 & 0.65 \\
        L2\_C2-4   & 38.86 & 2.34 \\
        L2\_C4-8   & 38.50 & \textbf{2.73} \\
        L3\_C2-4-8 & \textbf{39.39} & 2.01 \\
        \midrule
        AR Baseline & 21.57 & 0.65 \\
        \bottomrule
    \end{tabular}
    \caption{Test accuracy (\%) on questions with associated
    reasoning chains exceeding 5,000 tokens.}
    \label{tab:generalization}
\end{table}

\section{Discussion}
In this work, we demonstrate that global, diffusion reasoning can achieve both improved reasoning accuracy and substantial inference speedups. In contrast to natural language reasoning, this latent reasoning need not require thousands or even tens of reasoning blocks; refining just \textit{four} latent blocks before generating the final answer leads to higher test-time accuracy than our autoregressive baseline. Though prior works identify a trade-off between parallel generation and performance in diffusion models \cite{li2026surveydiffusionlanguagemodels, he2026reasoning}, our results demonstrate the potential of global latent diffusion to improve both. 

A possible explanation for the improvements witnessed in GLaD is reasoning structure. Autoregressive models' left-to-right generation order may force them to commit to answer tokens early \cite{yu2026thinking}, and reasoning tasks themselves are not always structured sequentially \cite{biju2026sprint}. By mapping long natural language reasoning to a compressed latent space, and refining latent blocks in parallel rather than sequentially, GLaD may allow the model greater flexibility in organizing intermediate reasoning, which may explain the improved accuracies on the two datasets. 
In our results, we also witness multi-level configurations outperforming single-level ones. This suggests that latent representations may benefit from some organization, though more investigation is needed.  

\textbf{Limitations and Future Work: } Currently, our experiments are limited to one model backbone and two reasoning datasets. Future work should compare more autoregressive baselines, longer reasoning chain lengths, and broader reasoning tasks.  

\bibliography{custom}

\appendix

\section{Dataset Construction}
\label{app:dataset_construction}

\subsection{Curation}
\textbf{OpenScienceReasoning:} All training, validation, and test data is obtained from OpenScienceReasoning-2. All three splits consist of unique questions, with 100,000 training samples, 2,000 validation samples, and 2,000 test samples. 

\textbf{OpenCodeReasoning:} Training and validation is obtained from OpenCodeReasoning, while test data is obtained from Python questions of OpenCodeReasoning-2 \cite{ahmad2025opencodereasoning2}. Due to the limited number of distinct questions in the original dataset, multiple reasoning traces per question are permitted in the training set. On the other hand, validation and test sets consist of unique questions
only. The validation set contains 1,743 questions
rather than 2,000 due to the limited number of
available unique questions, and the test set consists of 2,000 unique Python questions from OpenCodeReasoning-2. We ensure there is no overlap across training, validation, and test splits for both OpenCodeReasoning and OpenScienceReasoning. 

\subsection{Length Filtering}
Questions with reasoning chains exceeding 5,000 tokens as determined by the Llama-3.1-8B tokenizer are excluded from the training dataset in order to constrain VAE sequence length. However, they are included in test and validation sets. Table \ref{tab:dataset_statistics} displays how many questions in the validation and test sets are associated with these longer reasoning chains. While OpenScienceReasoning's test and validation sets mostly contain questions associated with under-5,000-token reasoning chains, OpenCodeReasoning's test and validation sets demonstrate the opposite, with over 70\% of questions being associated with over-5,000-token reasoning chains. 

\begin{table}[t]
    \centering
    \small
    \begin{tabular}{llrrr}
        \toprule
        Dataset & Split & $\leq$5k & $>$5k & \% $>$5k \\
        \midrule
        OpenScience & Train & 100,000 & 0 & 0.0 \\
                    & Val   & 1,383 & 617 & 30.9 \\
                    & Test  & 1,439 & 561 & 28.1 \\
        \midrule
        OpenCode & Train & 100,000 & 0 & 0.0 \\
                 & Val   & 518 & 1,225 & 70.3 \\
                 & Test  & 459 & 1,541 & 77.1 \\
        \bottomrule
    \end{tabular}
    \caption{Distribution of reference reasoning chain
    lengths across dataset splits. Lengths are measured
    using the Llama-3.1-8B tokenizer.}
    \label{tab:dataset_statistics}
\end{table}

Additionally, questions exceeding 512 tokens in OpenScienceReasoning, and 2,000 tokens in OpenCodeReasoning, are truncated, though this occurs in less than 1\% of the training data. Final answers have a 512-token cap in OpenScienceReasoning and 2,500-token cap in OpenCodeReasoning, and all ground-truth final answers fall within these caps.

\section{Additional Training Details}
\label{app:additional_training_details}
All GLaD configurations, autoregressive baselines, and VAEs utilize the Llama-3.1-8B transformer backbone. The transformer has a 4,096-dimensional backbone and latent blocks are 512-dimensional. Table \ref{tab:training_hyperparameters} summarizes the training hyperparameters used for each configuration. 

\begin{table}[t]
    \centering
    \small
    \setlength{\tabcolsep}{3pt}
    \renewcommand{\arraystretch}{1.15}
    \begin{tabular}{@{}lcccc@{}}
        \toprule
        \textbf{Parameter} & \textbf{VAE} &
        \textbf{Stage 1} & \textbf{Stage 2} &
        \textbf{AR} \\
        \midrule
        Effective epochs & 1 & 1 & 1 & 1 \\
        \midrule[0.2pt]
        \shortstack[l]{Effective\\batch size} & 8 & 8 & 2 & 16 \\
        \midrule[0.2pt]
        Training steps & 12,500 & 12,500 & 50,000 & 6,250 \\
        \midrule[0.2pt]
        Warmup steps & 625 & 625 & 2,500 & 312 \\
        \midrule[0.2pt]
        Learning rate & 2e-5 & 1e-5 & 3e-5 & 2e-5 \\
        \midrule[0.2pt]
        Optimizer & AdamW & AdamW & AdamW & AdamW \\
        \midrule[0.2pt]
        LR scheduler & Cosine & Cosine & Cosine & Cosine \\
        \midrule[0.2pt]
        Weight decay & 0.03 & 0.02 & 0.02 & 0.03 \\
        \midrule[0.2pt]
        Precision & BF16 & BF16 & BF16 & BF16 \\
        \midrule
        LoRA rank ($r$) & 512 & 512 & 512 & 512 \\
        \midrule[0.2pt]
        LoRA alpha ($\alpha$) & 256 & 256 & 256 & 256 \\
        \midrule[0.2pt]
        LoRA dropout & 0.05 & 0.05 & 0.05 & 0.0 \\
        \midrule[0.2pt]
        \shortstack[l]{LoRA target\\modules} &
        \multicolumn{4}{c}{\texttt{q\_proj}, \texttt{v\_proj}} \\
        \bottomrule
    \end{tabular}
    \caption{Training hyperparameters for all GLaD
    training stages and the autoregressive baseline.
    All stages use a cosine learning rate scheduler
    with warmup.}
    \label{tab:training_hyperparameters}
\end{table}

Following LaDiR, we apply two robustness
augmentations during VAE training. We perturb the final-level
latent blocks with isotropic Gaussian noise
$\eta \sim \mathcal{N}(0, k^2I)$, where $k=3$, and randomly
substitute encoder input tokens with tokens sampled uniformly
from the vocabulary with probability $p=0.3$. 

\section{Inference Estimation Details}
\label{app:inference}
Inference times are measured by dividing wall-clock duration by the number of questions in the validation set. Due to training interruptions, they are obtained from varying subsets of the validation data. In OpenScienceReasoning, inference times for all GLaD configurations were computed for the entire validation set, while inference times for the autoregressive baseline were based on 208 of the 2,000 questions in the validation set. In OpenCodeReasoning, inference times for GLaD configurations were computed for validation subsets ranging from 31 to 1,199 questions, and 71 questions for the autoregressive baseline. As a result, we report all inference speedups as estimates. 

\end{document}